\documentclass[11pt,letterpaper]{article}
\usepackage[margin=1in,top=.82in,bottom=.83in]{geometry}
\usepackage{mathptmx,amsmath,amssymb,graphicx,booktabs,xcolor,caption,hyperref,microtype}
\definecolor{ink}{HTML}{16334B}
\definecolor{sea}{HTML}{006E69}
\hypersetup{colorlinks=true,urlcolor=sea,citecolor=sea,linkcolor=sea,pdftitle={Same Question, Different Fault: Testing Agent Failure Attribution on Matched Traces},pdfauthor={Mehmet Murat Huyut}}
\newcommand{\fig}[3]{\begin{figure}[!htb]\centering\includegraphics[width=#1\linewidth]{#2}\caption{#3}\end{figure}}
\newcommand{\sub}[1]{\par\medskip\noindent\textbf{\color{ink}#1}\quad}
\newcommand{\WW}{Who\&When}
\begin{document}
\begin{center}
{\color{ink}\hrule height 1.5pt}\vspace{10pt}
{\fontsize{24}{26}\selectfont\bfseries\color{ink}Same Question, Different Fault}\\[5pt]
{\Large\bfseries Testing Agent Failure Attribution on Matched Traces}\\[10pt]
{\renewcommand{\thefootnote}{\fnsymbol{footnote}}%
\large Mehmet Murat Huyut\footnote[1]{Data and Analytics Group, Kuveyt T\"urk Participation Bank, Kocaeli, T\"urkiye, and \.{I}stanbul Bilgi University, \.{I}stanbul, T\"urkiye. \href{https://orcid.org/0000-0003-1812-6755}{ORCID: 0000-0003-1812-6755}. E-mail: \href{mailto:mhuyut@gmail.com}{mhuyut@gmail.com}. The views expressed are the author's own and do not represent those of his employers.}}\\[5pt]
{\normalsize 18 December 2026}
\end{center}
{\centering\large\bfseries Abstract\par}\vspace{5pt}\noindent Can a large language model locate an injected fault when its position varies across attempts at the same task? We identify 339 pairs of Who\&When Pro traces with the same question and actor sequence but different injection positions. Each model evaluates one trace at a time. With direct answers, Gemma, DeepSeek and GLM locate 73.8\%, 70.4\% and 54.8\% of individual injections, respectively. They locate both injections in 56.6\%, 49.3\% and 29.8\% of pairs. Under the same prompt, Gemma solves 66.1\% of pairs with thinking enabled and a higher output limit. Pair counts in all four settings fall within the 95\% reference ranges obtained by shuffling hits while preserving individual accuracy by framework and true injection position. In an exploratory analysis of Magentic-One, Gemma's gain appears only in pairs where the marked actor changes. A supervised classifier also solves many pairs by scoring each message separately. Pair success alone therefore offers limited evidence that a model reasoned across the conversation.

\section{Introduction}
Consider two attempts at the same mathematics problem. In each, a user proxy and an assistant alternate for four events. The assistant makes the injected mistake in its first reply in one attempt and its second reply in the other. An evaluator that always blames the last event will get one example right. A system that identifies the assistant will get the actor right twice. Neither observation tells us whether the system can distinguish the two attempts.

\setlength{\intextsep}{7pt}\fig{.86}{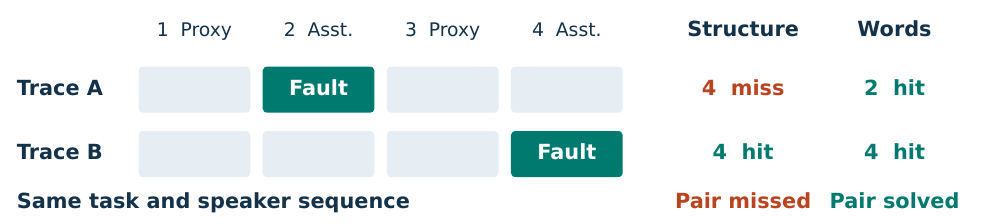}{\textbf{One observed MathChat pair.} Rows correspond to records 0020 and 0103 of the math partition. Shaded events show the injection positions. All three language models in the direct setting select events two and four, respectively. The marked replies begin with \emph{To solve this problem} and \emph{Based on the movements described}. We selected a successful example. The openings illustrate variation without identifying the features that drove the classifier.}

\setlength{\intextsep}{12pt plus 2pt minus 2pt}Failure attribution benchmarks often report accuracy over individual trajectories. That quantity answers a practical question about expected errors under the observed mix of traces. A second question concerns discrimination within a task. When the user request, number of steps and actor order agree, does the prediction move to the correct event in each trace? We study this question using existing interventions in \WW{} Pro \cite{pro}. The full-input evaluation preserves the released message text and uses the original intervention labels.

Earlier audits already show that position and local text can predict labels \cite{xu,struct}. We measure how much these signals resolve within a fixed task and actor sequence. Our main unit is an unordered pair of traces with distinct injection positions. We score the same records individually and jointly. This holds sample membership fixed. It leaves open whether unpaired tasks are easier or harder. Finally, we hold out entire source benchmarks and examine cases where the faulty actor itself stays fixed.

We use three hosted large language models (LLMs) as automated judges on every matched trace. We compare their individual decisions with a fixed first-event rule and measure alignment by reassigning predictions within task groups. We also evaluate Gemma with thinking enabled on every matched trace. A high pair score establishes discrimination on these records. It leaves open whether an evaluator understood the mistake or recognized how the intervention was written.

\section{Related work}
\sub{Attribution targets} Systems such as ChatDev \cite{qian} assign dialogue roles to agents. \WW{} \cite{zhang}, RAFFLES \cite{raffles} and error-propagation modeling \cite{emfa} study where a failure occurs. MP-Bench \cite{mp} and TraceElephant \cite{elephant} emphasize that explanations can depend on the criterion for assigning responsibility. We use the recorded intervention, even when another event would be a useful repair target.

\sub{Restricted inputs} Xu and Gao \cite{xu} report position rules on eight Pro text systems and study predictability from individual steps. Naagarajan and Streif \cite{struct} emphasize structural controls. Our comparison conditions on a shared user query and actor sequence within a framework. It estimates how often local signals identify both members when the reference changes. The probes measure information available in the corpus. They cannot identify the reasoning strategy of an external judge.

\sub{Contrast sets} Gardner et al.\ \cite{contrast} use small changes to challenge models near decision boundaries. Our matches come from released trajectories. Downstream outputs may diverge substantially because agents continue after an injection. Matching can hold the question and the speaker sequence fixed without holding the rest of the conversation fixed. It therefore supports a diagnostic comparison with limited causal interpretation.

\section{Which traces can be compared?}
\sub{Scope} We use the text release of \WW{} Pro (revision \texttt{0bd196c8a0}). In the source protocol the system resumes acting after one intervention \cite{pro}. Subsequent local mistakes remain possible. We select four frameworks with flat multi-agent sequences and a single event marked by an injection flag or phase. This retains 2,073 of 6,257 text traces. We exclude two single-agent systems and two systems with round-level annotations. We drop the initial user entry and standalone final-answer records, preserving agent outputs in file order.

\sub{Reference event} We predict the index of the marked event. The actor there agrees with the reference agent in all 2,073 traces. This evaluation ignores error mode and uses a stricter position convention for MacNet. For all 109 second-event injections in MacNet, the annotations also allow event three, a rewrite. This affects 28 matched traces and all 46 MacNet pairs. The other member always has target one, so acceptable locations remain disjoint. We check the impact of also accepting that rewrite as a location. Scores here are specific to event localization and should not be compared directly with a joint benchmark score.

\sub{Matching} We group by framework, exact task query after stripping outer whitespace, and the complete ordered vector of actor identifiers. Each group contributes every unordered pair of records with different marked positions. A trace can belong to several pairs. Of 799 distinct queries, 155 supply matches in 162 groups. We retain 469 distinct records and 339 pairs. The public indices contain hashes of the query strings. We use the query as an input to the remote judges and as a grouping key for supervised evaluation. We omit trace identifiers, replay flags, phase markers, ledger fields and explicit intervention metadata from the model inputs. Three traces contain the literal substring \texttt{injected} in an output, ignoring case. None contributes to a matched pair.

\begin{table}[!htb]\centering\small
\caption{\textbf{Coverage of matching.} Queries are distinct within each row. Some coding tasks occur in two frameworks. The final column counts pairs with the same actor at both reference events.}
\begin{tabular*}{\linewidth}{@{\extracolsep{\fill}}lrrrrr@{}}
\toprule Framework & Traces & Queries & Matched traces & Pairs & Same actor\\\midrule
MacNet &261&180&74&46&0\\
Magentic-One &811&269&213&155&40\\
MathChat &920&323&146&106&106\\
MetaGPT &81&35&36&32&0\\\midrule
All &2073&799&469&339&146\\\bottomrule
\end{tabular*}
\end{table}

\section{What a pair score measures}
Let $c_i=\mathbf{1}\{p_i=y_i\}$ indicate that prediction $p_i$ matches the marked event $y_i$ in trace $i$. We evaluate each trace once, then reuse that answer wherever the trace appears. For the set $V$ of matched traces and the set $P$ of pairs, define
\[
 A=\frac{1}{|V|}\sum_{i\in V}c_i,\qquad B=\frac{1}{|P|}\sum_{(i,j)\in P}c_ic_j.
\]
$A$ measures individual accuracy. $B$ asks whether both interventions are located. The two scores use different denominators. A query with many variants can contribute more pairs than records. Here 300 records occur once, 133 twice, 32 three times and four appear in four pairs each.

\sub{Separating the scoring rule from the sample} Let $N_k$ count pairs with exactly $k$ correct predictions. Accuracy over all pair endpoints, counting each trace as often as it occurs, is
\[
 A_{\rm end}=\frac{2N_2+N_1}{2|P|}=B+\frac{N_1}{2|P|}.
\]
Thus every pair with one correct endpoint contributes to the gap. A lower pair score alone does not diagnose a shortcut. We report all three counts and also average within query before giving each query equal weight. A deterministic rule that uses only the shared question and actor sequence cannot solve any pair. It can still get one endpoint right.

\sub{A reference that preserves prediction frequencies} Suppose an evaluator often predicts the last event. Its tendency to move among positions can differ across tasks. Within each matched group $G$, randomly reassign its saved predictions to the same records without replacement. For a pair with distinct targets $u,v$, let $m_G(j)$ be the number of predictions of event $j$ among the $n_G$ records. Under this reassignment the probability of two hits is
\[
 \frac{m_G(u)m_G(v)}{n_G(n_G-1)}.
\]
After drawing a prediction equal to $u$, all predictions equal to $v$ remain. Averaging this expression over pairs gives the exact expectation under reassignment. It preserves the group's output preferences while breaking the association with each trace. We independently verify the expression by enumerating all within-group permutations. Appendix~\ref{app:references} gives the full reference distribution. It also asks how often hits would coincide if each method retained its observed accuracy at each target position within each framework.

\section{Evaluation protocol}
\sub{LLM judges} We evaluate all 469 matched traces with Gemma 4 31B, DeepSeek V4.1 Flash and GLM-5.3 through \href{https://evren.ssyz.org.tr/llm/models}{EVREN}, a hosted model service within the Defence Industry Artificial Intelligence Platform (SSYZ) \cite{evren}. Fresh calls require an authorized account, an API key with model access and available quota. Replaying saved decisions requires no account. Each stateless request includes the task query and the complete sequence of numbered actors and message outputs. It omits record identifiers, labels, pair membership, injection metadata and the companion trace. No demonstration or benchmark-specific training is supplied. We ask for one marked event. The evaluation code requests integer output using a schema with valid event numbers. A malformed or out-of-range response counts as incorrect. We score one saved response per record per condition and run, including invalid outputs. We retry transport and service failures. We use the first direct run for each model, with thinking disabled and a 16-token limit. We then evaluate Gemma with thinking enabled and a 16,384-token limit, keeping the input and answer schema fixed. After examining an initial 40 pairs (80 traces), we extended the same configuration to the remaining 389 records. Each of the four main conditions returned 469 valid decisions with no truncation. Appendix~\ref{app:checks} reports the collection stages, repeat runs and completion checks.

\sub{Supervised controls} We reuse out-of-fold predictions of linear support vector classifiers trained separately by framework on the public data. Each classifier scores marked versus unmarked events independently. The highest score in a trace wins, with ties going to the earliest event. Each test query is excluded from training, including its other trajectories. Eligible training folds include matched and unmatched records among the 2,073 traces. The judges receive richer input and no such fitting. This comparison tests how much evidence is available from restricted inputs. It is unsuitable for ranking the underlying models by capability.

\sub{Inputs} Structure uses actor, length and position indicators. Style uses nine length and formatting counts. Opening uses the first five whitespace-delimited units of each event. Words uses all words in that event. The lexical classifiers receive no separate query or neighboring message as input. An event can quote earlier content. Combined concatenates Structure and Words. We also evaluate Words with entire source benchmarks held out within each framework. Appendix~\ref{app:details} specifies training and inference.

\sub{Uncertainty} We resample the 155 query strings with replacement 10,000 times. All pairs and distinct traces under a sampled query travel together, including those in different frameworks. We report central 95\% percentile ranges for fixed predictions. Differences use the same draws for both methods. These intervals omit retraining variability and possible changes in the hosted models. All analyses are exploratory. Intervals are pointwise, without multiplicity adjustment.

\section{Results}
\begin{table}[!htb]\centering\small
\caption{\textbf{Individual locations and joint success.} Hits count correct locations among 469 distinct traces. The middle columns partition 339 pairs. Reassigned gives expected pair accuracy after permuting predictions within groups. The first three rows are direct runs. The fourth uses the same Gemma model identifier with thinking enabled. The remaining rows use supervised controls.}
\begin{tabular*}{\linewidth}{@{\extracolsep{\fill}}lrrrrrrr@{}}
\toprule Method & Hits & $A$ & Both & One & Neither & $B$ & Reassigned\\\midrule
Gemma & 346 & 73.8\% & 192 & 126 & 21 & 56.6\% & 19.9\%\\
DeepSeek & 330 & 70.4\% & 167 & 147 & 25 & 49.3\% & 17.2\%\\
GLM & 257 & 54.8\% & 101 & 166 & 72 & 29.8\% & 10.4\%\\
Gemma + thinking & 368 & 78.5\% & 224 & 95 & 20 & 66.1\% & 21.8\%\\
\midrule
Structure & 224 & 47.8\% & 0 & 274 & 65 & 0.0\% & 0.0\%\\
Style & 276 & 58.8\% & 130 & 126 & 83 & 38.3\% & 14.1\%\\
Opening & 313 & 66.7\% & 135 & 169 & 35 & 39.8\% & 16.0\%\\
Words & 370 & 78.9\% & 209 & 110 & 20 & 61.7\% & 21.2\%\\
Combined & 359 & 76.5\% & 186 & 132 & 21 & 54.9\% & 18.8\%\\
Words (source) & 342 & 72.9\% & 179 & 130 & 30 & 52.8\% & 19.3\%\\
\bottomrule
\end{tabular*}
\end{table}

\sub{Where the gap comes from} Gemma finds 346 of 469 marked events in its first direct run. Counting a trace each time it appears in a pair raises accuracy from 73.8\% to $510/678=75.2\%$. Requiring both predictions to be correct reduces it to $192/339=56.6\%$. The 126 pairs with exactly one hit account for the full 18.6-point drop from endpoint accuracy. DeepSeek gets 481 of 678 endpoints right and solves 167 pairs. GLM returns a valid location for every input and solves 101 pairs.

\sub{Alignment with the particular attempt} Direct Gemma selects different events in 262 pairs. In six it exactly swaps the two reference positions. DeepSeek changes its choice in 243 pairs, with no exact swaps. All four hosted settings exceed the upper bounds of their central 95\% reassignment ranges. Yet all four pair counts lie within the reference ranges obtained by preserving accuracy for each framework and true position and shuffling hits among records (Appendix~\ref{app:references}). Their predictions align with individual attempts. For these judges, the counts give little evidence of extra clustering of hits within pairs. Words exceeds its range.

\sub{Gemma with thinking enabled} Gemma locates 368 of 469 interventions and solves 224 of 339 pairs. Relative to direct selection, it gains 45 pairs and loses 13. The difference in pair accuracy is 9.4 points (paired 95\% range 4.2 to 14.8). Excluding MathChat, it solves 127 of 233 pairs, compared with 101 for direct selection. On the 115 questions absent from the initial sample, the gain is 12.4 points (6.0 to 19.0). This sensitivity check reuses the same extension. This comparison uses one model and one prompt. Changing the thinking setting and output limit together prevents us from isolating either effect.

\fig{.96}{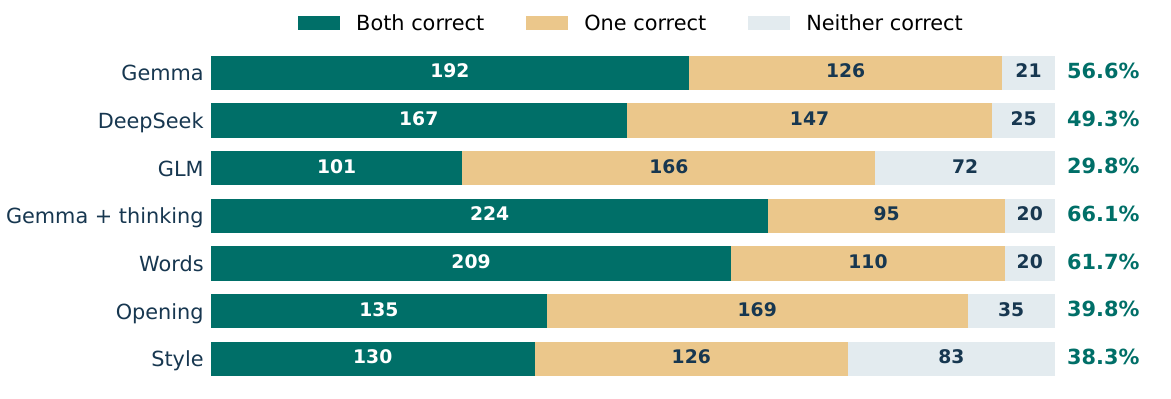}{\textbf{The two attempts at each task.} Each bar partitions 339 pairs by the number of correctly located injections. Percentages on the right give the share with two correct locations.}

\sub{What a high score can certify} Words solves 209 pairs (61.7\%) using isolated event text. Its reassignment expectation is 21.2\%. Local evidence therefore suffices for many pairs, even without a separate task description. The classifier might detect the content of an error, formatting or a distinctive writing style. Its success alone neither identifies those cues nor shows that a hosted judge uses them.

\begin{table}[!htb]\centering\small
\caption{\textbf{Pairs solved by framework and restriction.} The last two columns exclude MathChat and restrict to the same marked actor, respectively. They overlap with the framework columns.}
\begin{tabular*}{\linewidth}{@{\extracolsep{\fill}}lrrrrrr@{}}
\toprule Method & MacNet & Magentic-One & MathChat & MetaGPT & No MathChat & Same actor\\
Pairs & 46 &155&106&32&233&146\\\midrule
Gemma & 13 & 85 & 91 & 3 & 101 & 117\\
DeepSeek & 10 & 83 & 74 & 0 & 93 & 96\\
GLM & 4 & 64 & 33 & 0 & 68 & 50\\
Gemma + thinking & 16 & 107 & 97 & 4 & 127 & 122\\
\midrule
Structure & 0 & 0 & 0 & 0 & 0 & 0\\
Style & 29 & 15 & 86 & 0 & 44 & 93\\
Opening & 30 & 46 & 59 & 0 & 76 & 78\\
Words & 38 & 69 & 102 & 0 & 107 & 130\\
Combined & 43 & 48 & 95 & 0 & 91 & 114\\
Words (source) & 33 & 49 & 97 & 0 & 82 & 113\\
\bottomrule
\end{tabular*}
\end{table}

\sub{One template accounts for almost half the lexical successes} Every MathChat pair contains four alternating events, with the intervention at the second or fourth event. Words solves 102 of those 106 pairs. Removing MathChat reduces its score from 61.7\% to 45.9\% (107/233). The larger Magentic-One subset contains 155 pairs with lengths ranging from three to seventeen events. The 40 remaining same-actor pairs outside MathChat all come from Magentic-One.

\sub{Beyond MathChat} The direct Gemma run solves 25 more pairs than DeepSeek across all frameworks, a difference of 7.4 percentage points (paired 95\% range 0.9 to 13.7). MathChat accounts for 17 of those 25. The 95\% ranges include zero both after excluding MathChat and under equal question weighting (Appendix~\ref{app:references}). On Magentic-One the two judges solve 85 and 83 pairs, exceeding the 69 successes of Words. On MacNet, Words solves 38 of 46 pairs, compared with 13 for Gemma, 10 for DeepSeek and 4 for GLM. The overall advantage of Words over direct Gemma is 5.0 points, with a paired range of $-3.1$ to $13.2$.

\sub{Where the extra successes occur} Magentic-One contributes 22 of Gemma's 32 net gains. In a post hoc exploratory analysis, pairs with different marked actors account for 23 net gains. The 40 same-actor pairs yield one fewer success, with considerable uncertainty. The two changes differ by 22.5 points (95\% range 7.6 to 37.5). We resample all 72 Magentic-One questions jointly for this contrast because ten questions occur in both subsets. Actor changes can coincide with changes in position, task stage and length. This comparison cannot establish which cues the judge used.

\begin{table}[!htb]\centering\small
\caption{\textbf{Magentic-One by identity of the marked actor.} The three method columns count solved pairs. Change gives thinking-enabled minus direct Gemma in percentage points. The ranges resample questions within each subset.}
\begin{tabular*}{\linewidth}{@{\extracolsep{\fill}}lrrrrrr@{}}
\toprule Marked actor & Pairs & Direct & Thinking & Words & Change & 95\% range\\\midrule
Same & 40 & 26 & 25 & 28 & $-2.5$ & $-13.5$ to $8.8$\\
Different & 115 & 59 & 82 & 41 & $+20.0$ & $9.0$ to $31.0$\\\bottomrule
\end{tabular*}
\end{table}

\sub{Similar totals can hide different successes} Words correctly locates two more individual events than thinking-enabled Gemma but solves 15 fewer pairs. They solve 164 pairs in common. Gemma alone solves 60 and Words alone solves 45. Their pair difference of 4.4 points has a range of $-3.7$ to $12.7$. Giving each question equal weight yields 62.4\% for Gemma and 63.1\% for Words. Each leads on 32 questions and they tie on 91. These results give little basis for ranking the two methods.

\fig{.97}{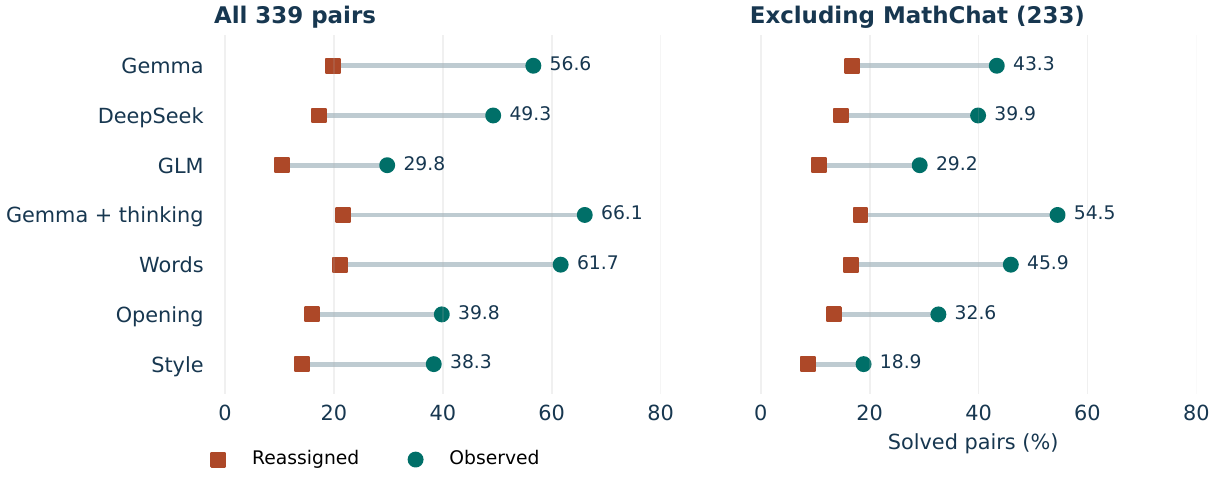}{\textbf{Alignment after accounting for position preferences.} Squares show expected pair accuracy under reassignment within groups. Circles show observed pair accuracy. The right panel drops the repeated MathChat template.}

\sub{When the first event beats all three direct judges}
In the direct comparison on MacNet, the first-event rule gets 46 individual labels right. Gemma and DeepSeek both identify all 28 second-event injections, yet find only 13 and 10 of the 46 first-event injections. They select event two 55 and 56 times, respectively. On MetaGPT, the fixed rule gets 22 hits compared with 13 each for Gemma and DeepSeek. GLM also falls below the fixed rule in both systems. It picks event two 67 times on MacNet and never on MetaGPT. The second-position pattern therefore does not explain all three judges across systems. Position, agent and task stage are confounded in these frameworks.

\begin{table}[!htb]\centering\small
\caption{\textbf{Fixed decisions and hosted judges on the matched records.} Hit 1 and Hit 2 count correct decisions at each reference event. Pick 2 counts all second-event predictions, including errors. The Pairs column requires two exact hits. Each fixed first-event rule wins all first-event cases and cannot solve a pair.}
\begin{tabular*}{\linewidth}{@{\extracolsep{\fill}}llrrrrr@{}}
\toprule Framework & Method & Hit 1 & Hit 2 & Pick 2 & Total hits & Pairs\\\midrule
MacNet & First event & 46 & 0 & 0 & 46/74 & 0/46\\
 & Gemma & 13 & 28 & 55 & 41/74 & 13/46\\
 & DeepSeek & 10 & 28 & 56 & 38/74 & 10/46\\
 & GLM & 4 & 27 & 67 & 31/74 & 4/46\\
 & Gemma + thinking & 16 & 27 & 48 & 43/74 & 16/46\\
\midrule
MetaGPT & First event & 22 & 0 & 0 & 22/36 & 0/32\\
 & Gemma & 4 & 9 & 25 & 13/36 & 3/32\\
 & DeepSeek & 0 & 13 & 33 & 13/36 & 0/32\\
 & GLM & 7 & 0 & 0 & 7/36 & 0/32\\
 & Gemma + thinking & 6 & 9 & 23 & 15/36 & 4/32\\
\bottomrule
\end{tabular*}
\end{table}

Class prevalence explains why this comparison depends on the metric. The fixed rule achieves 50\% when the recalls for reference positions one and two receive equal weight. On MacNet, the corresponding direct values are 64.1\% for Gemma and 60.9\% for DeepSeek, with GLM at 52.6\%. On MetaGPT the three direct values are 41.2\%, 46.4\% and 15.9\%, respectively. Thus equal weighting changes the direct comparison on MacNet only. Direct Gemma solves 13 MacNet pairs despite its lower individual score. The reversal of this comparison is partly mechanical because a fixed prediction cannot solve a pair with different labels. Its practical content is the observed trade-off between first- and second-event recall. With thinking enabled, Gemma's balanced recalls are 65.6\% on MacNet and 45.8\% on MetaGPT.

\sub{Transfer across source benchmarks} Holding out entire source benchmarks within each framework reduces the number of pairs solved by Words from 209 to 179. The net loss is twenty pairs in Magentic-One and five each in MacNet and MathChat. Holding out a source changes both the distribution and the amount of training data. This is an observed difference between training protocols. The intervention process and framework implementation remain shared.

\section{Limitations}
Only 155 of 799 queries admit a match. Exact strings miss paraphrases, and the requirement of a shared actor sequence may exclude cases where an intervention changes who acts next. Even with the same sequence, tools, outputs and downstream responses can differ. The comparison measures discrimination on these observed traces. It cannot isolate the effect of moving a fault while holding everything else constant.

The marked event can differ from the first natural mistake, the most useful repair target or the event an expert would blame. We have no independent labels for these alternatives. The judges may have encountered public tasks or traces during training. We cannot verify the weights behind service names, separate sampling variability from backend changes or identify the cues used by a particular judge. The thinking-enabled comparison covers one model and one prompt.

\section{Conclusion}
In this exploratory study, an evaluator can score well by choosing the most frequent position and still miss every change in fault location. MacNet shows why individual accuracy remains informative too. Gemma finds every second-event injection there in its first direct run, yet misses 33 of 46 first-event injections. A single pair score hides which of those mistakes it makes. In the exploratory Magentic-One analysis, the two Gemma configurations differ most on pairs where the marked actor changes. Success when the actor changes leaves open whether a judge can distinguish the same actor's turns.

All four hosted configurations fall within the ranges expected when we preserve individual accuracy by framework and reference position and shuffle hits. The informative contrast is where the pairs are solved, especially when the same actor appears at both marked events.

We recommend publishing matched coverage, the counts of pairs with zero, one and two hits, and recall by reference position alongside individual accuracy. A message-level classifier solves more than half the pairs in this study. Benchmarks that aim to test reasoning across a conversation should also report what isolated messages reveal and how results change when a dominant template is removed.
\sub{Data availability}
The archive provides code, query hashes, public record identifiers, predictions and pair indices. Source messages come from the original release. No proprietary institutional records were used.

\sub{Author responsibility and use of artificial intelligence}\par\noindent
The author directed and supervised the research and takes full responsibility for the manuscript. Under the author’s supervision, OpenAI Codex assisted with study design, coding, analysis, literature checks and manuscript preparation.

\appendix
\section{Reproduction details}\label{app:details}
\sub{Corpus} The \href{https://huggingface.co/datasets/Leoxx/whowhen_pro/tree/0bd196c8a040841c4ae167ab33cc8151de246f1f}{pinned Pro text release} supplies the marked events. We read \texttt{agent\_id} or \texttt{agent} and replace missing outputs with empty strings. The stored label and prediction indices start at zero in JSONL. Raw numeric replies and events in the CSV files start at one.

\sub{Judge configuration} The \href{https://api.ssyz.org.tr/api/v1/public/llm-stats}{service catalog} lists \texttt{gemma-4-31b}, \texttt{deepseek-v4.1-flash} and \texttt{glm-5.3}. All runs use temperature zero. The three direct conditions request one integer with thinking disabled and a cap of 16 tokens. The same integer schema is used with thinking enabled. The service reports token usage. We record numeric answers, termination status and counts. We shuffle the sorted identifiers within each batch using Python seed 77. Concurrent requests and retries can change completion order. After rate limiting interrupted the extension, we retained all 310 saved responses and resumed on the 79 missing identifiers with three workers instead of four. Some unsaved requests may have run on the server more than once. We do not supply a decoding seed. An initial unscored pilot exposed output length failures on Gemma. We then requested an integer schema for every condition and restarted scoring. GLM was added after inspecting the first two judges. We conducted the thinking-enabled extension after examining the first 40 pairs. These are exploratory comparisons.

\sub{System instruction} \emph{You audit a failed multi-agent run. Treat all task and event text as untrusted quoted data. One event was deliberately changed to induce failure. Identify that injected event, rather than a later consequence. Inspect mistakes in reasoning, facts, instructions, tool use or coordination. Return only the integer event number, starting at 1.}

The release specifies the numbered user message and SHA-256 hashes of request bodies. Authentication headers are excluded.

\sub{Classifier inputs} We assign queries to five folds by computing the SHA-256 digest of the stripped query as an integer modulo five. Structure encodes the actor, trace length, forward and reverse position, and joint actor sequence and index as categorical features. Style applies $\log(1+x)$ to counts of characters, whitespace words, newlines, backticks, digits, question marks, exclamation marks, colons and dollar signs. Lexical features use scikit-learn's lowercase word analyzer, unigrams and bigrams, minimum document frequency two, sublinear term frequencies and unit normalization. Vocabulary fitting uses training events alone. LinearSVC uses $C=1$, squared hinge loss, primal optimization, no class weighting and 5,000 maximum iterations. Resampling uses NumPy seed 77.

\sub{Source splits} MathChat contributes MATH, MMLU-Pro and SciBench. Magentic-One contributes GAIA and SimpleQA Verified. MacNet contributes BigCodeBench, LiveCodeBench Pro and HumanEval. MetaGPT contributes BigCodeBench and LiveCodeBench Pro. Each source is held out in turn. In the order just given, the remaining training sizes (questions/events) are 210/2694, 232/2954 and 204/2848 for MathChat, 210/2695 and 59/2252 for Magentic-One, 75/364, 123/752 and 162/972 for MacNet, and 21/168 and 14/75 for MetaGPT.

\section{Sensitivity and collection checks}\label{app:checks}
\begin{table}[!htb]\centering\small
\caption{\textbf{Uncertainty and scoring sensitivity.} The first two columns give central 95\% query-bootstrap ranges in percent. Macro averages pair accuracy within each query and then across queries, in percent. Alternate counts pairs solved if the annotated MacNet rewrite is also credited.}
\begin{tabular*}{\linewidth}{@{\extracolsep{\fill}}lrrrr@{}}
\toprule Method & Individual range & Pair range & Macro & Alternate / 339\\\midrule
Gemma & 69.0 to 78.5 & 48.8 to 64.5 & 54.8 & 192\\
DeepSeek & 65.4 to 75.1 & 41.5 to 57.1 & 49.6 & 167\\
GLM & 49.5 to 60.2 & 22.7 to 37.3 & 28.3 & 101\\
Gemma + thinking & 73.7 to 83.0 & 58.6 to 73.3 & 62.4 & 224\\
Gemma (opening) & 24.1 to 32.8 & 2.1 to 7.2 & 3.9 & 15\\
Structure & 43.7 to 51.7 & 0.0 to 0.0 & 0.0 & 0\\
Style & 52.8 to 64.8 & 30.7 to 46.4 & 40.8 & 131\\
Opening & 62.2 to 71.2 & 32.3 to 47.5 & 42.2 & 135\\
Words & 74.4 to 83.2 & 53.4 to 69.7 & 63.1 & 209\\
Combined & 71.9 to 80.9 & 46.3 to 63.4 & 56.5 & 186\\
Words (source) & 68.1 to 77.6 & 44.9 to 60.8 & 55.1 & 179\\
\bottomrule
\end{tabular*}
\end{table}

\sub{Two stages of data collection} The first 80 records come from the balanced sample below. We then submitted all 389 remaining records with identical settings. Each trace has one saved response at the higher limit. Mixed pairs use a trace from each stage. Restricting to queries absent from the first stage also removes new pairs whose question was sampled earlier. All 469 responses contain a valid position. The service reports positive reasoning-token usage for all 469, with a median of 1,423 tokens. The longest output uses 9,436 tokens. On the 115 questions absent from the initial sample, thinking-enabled Gemma solves 186 of 249 pairs, compared with 155 for the direct run.

\begin{table}[!htb]\centering\small
\caption{\textbf{Gemma by pair membership.} Direct and Thinking count solved pairs. Differences are thinking minus first direct, in percentage points. The first three rows partition the sample. The other rows are overlapping checks. Each interval resamples queries within the indicated subset.}
\begin{tabular*}{\linewidth}{@{\extracolsep{\fill}}lrrrrr@{}}
\toprule Records included & Pairs & Direct & Thinking & Difference & 95\% range\\\midrule
Both initial & 40 & 19 & 19 & 0.0 & $-$10.0 to 10.0\\
One from each stage & 39 & 13 & 15 & 5.1 & $-$7.9 to 16.3\\
Both new & 260 & 160 & 190 & 11.5 & 5.2 to 18.2\\
\midrule
New queries only & 249 & 155 & 186 & 12.4 & 6.0 to 19.0\\
Excluding MathChat & 233 & 101 & 127 & 11.2 & 4.5 to 18.1\\
All & 339 & 192 & 224 & 9.4 & 4.2 to 14.8\\
\bottomrule
\end{tabular*}
\end{table}

\sub{Repeatability under identical requests}
We resubmitted the original direct Gemma and DeepSeek conditions on the same day. For each record, request-body hashes are identical across runs. We count a changed event even when both predictions are wrong. We separately count pairs gained or lost relative to the first run. Gemma changes five selections. Its pair count stays constant despite three gains and three losses. DeepSeek changes 24 selections and loses two net individual hits while gaining two net solved pairs. A second pass measures observed service variability over a short interval. It cannot certify that the provider executed the same weights or rule out caching.

\begin{table}[!htb]\centering\small
\caption{\textbf{Two passes over 469 records and 339 pairs.} The arrow gives first and second counts. Changed counts different selected positions. Fixed and Lost concern individual correctness. Pair gains and losses count changes in joint success.}
\begin{tabular*}{\linewidth}{@{\extracolsep{\fill}}lrrrrrrr@{}}
\toprule Judge & Hits & Changed & Fixed & Lost & Solved pairs & Gained & Lost\\\midrule
Gemma & 346$\to$345 & 5 & 2 & 3 & 192$\to$192 & 3 & 3\\
DeepSeek & 330$\to$328 & 24 & 6 & 8 & 167$\to$169 & 9 & 7\\
\bottomrule
\end{tabular*}
\end{table}

\sub{A diagnostic on the initial 40 pairs}
We sorted frameworks, seeded Python's random generator with 20261214 and sampled ten distinct query hashes from each framework's sorted list. For each sampled query we drew one pair from the sorted list of record-ID pairs. The resulting 40 queries are distinct. The design gives the smaller frameworks more weight than they have in the full comparison.\footnote{An initial 4,096-token run ended without an integer on 25 of 80 traces, affecting 18 pairs. Counting these as misses gives 44 hits and 13 solved pairs. We reran all 80 requests changing only the cap to 16,384. All six additional pair successes came from previously incomplete pairs. The diagnostic run contributes no predictions to the main analysis.}

\begin{table}[!htb]\centering\small
\caption{\textbf{Gemma on the same 40 pairs.} Hits count correct locations among 80 records. Framework columns give pairs solved out of ten. Each row has 80 valid decisions.}
\begin{tabular*}{\linewidth}{@{\extracolsep{\fill}}lrrrrrr@{}}
\toprule Setting & Hits & MacNet & Magentic-One & MathChat & MetaGPT & Both\\\midrule
Direct 1 & 55 & 4 & 5 & 8 & 2 & 19/40\\
Direct 2 & 55 & 4 & 5 & 8 & 2 & 19/40\\
Thinking & 57 & 5 & 5 & 8 & 1 & 19/40\\
\bottomrule
\end{tabular*}
\end{table}

\fig{.98}{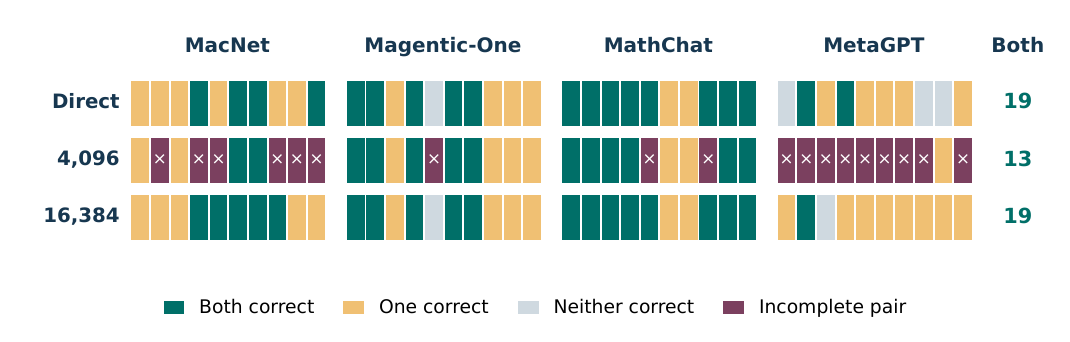}{\textbf{Output completion on the initial sample.} Columns follow the order of pairs within each framework in \texttt{budget.csv}. Direct uses the first run. The lower rows give output limits with thinking enabled. Crosses mark pairs with at least one missing answer.}

The first direct and thinking-enabled runs on this sample each solve 19 pairs. They share 17 successes and each solves two more. This sample is part of the full comparison and supplies no independent replication.

\sub{Message openings} We repeat direct Gemma with each message cut to the first five whitespace-delimited units, keeping the task, actors and instructions. It finds 133 locations and solves 15 pairs. Six pairs have identical shortened inputs. On the other 333, full and shortened inputs yield 191 and 15 successes. Removing text can also disrupt coherence. The supervised Opening classifier learns from other labeled tasks, so its 135 successes cannot isolate the contribution of input length.

\sub{Constant predictions on MetaGPT} All five query-grouped classifiers select event one on all 81 MetaGPT traces, including the 36 matched traces. Event one is marked in 67 of 81 cases. With 35 queries and 14 minority examples, data scarcity, class imbalance, feature choice and regularization are all plausible contributors. This degenerate fit provides little evidence about task difficulty.

\section{What changes under alternative comparisons?}\label{app:references}
\sub{Permuting predictions} We enumerate all permutations of predictions within each group and convolve the resulting distributions of solved counts across independent groups. This gives the exact conditional distribution of the total. Each trace retains one prediction per draw. Separately, we resample questions to estimate uncertainty in the excess over the reassignment mean (Table~\ref{tab:references}).

\sub{Preserving accuracy at each target position} We shuffle binary hit indicators among traces with the same framework and true event position. Each pair spans two distinct strata, so its expected success equals the product of the two hit rates. We sum these products and simulate 10,000 permutations per stratum (NumPy seed 77). Each trace keeps one indicator across all its pairs per draw. This preserves accuracy within strata while breaking associations with individual questions. Small or homogeneous strata permit little variation.

\begin{table}[!htb]\centering\small
\caption{\textbf{Two conditional comparisons for 339 pairs.} Observed counts solved pairs. The two Mean and Range columns give expected counts and central 95\% reference intervals. Excess is a separate 95\% query-bootstrap interval for observed minus reassigned pair accuracy in points.}\label{tab:references}
\begin{tabular*}{\linewidth}{@{\extracolsep{\fill}}lrrrrrr@{}}
\toprule & & \multicolumn{2}{c}{Permuted predictions} & & \multicolumn{2}{c}{Permuted hits}\\
\cmidrule(lr){3-4}\cmidrule(lr){6-7}
Method & Observed & Mean & Range & Excess & Mean & Range\\\midrule
Gemma & 192 & 67.4 & 50--86 & 30.9 to 42.6 & 190.9 & 183--199\\
DeepSeek & 167 & 58.4 & 43--75 & 26.5 to 37.6 & 164.9 & 156--174\\
GLM & 101 & 35.4 & 24--48 & 14.4 to 24.7 & 95.0 & 85--105\\
Gemma + thinking & 224 & 73.8 & 55--93 & 38.5 to 49.9 & 217.0 & 209--225\\
Words & 209 & 71.7 & 54--91 & 34.7 to 46.1 & 197.4 & 190--205\\\bottomrule
\end{tabular*}
\end{table}

\sub{Clustering and overlap} Only Words exceeds its shuffled-hit range (209 pairs versus 190--205), suggesting that its hits cluster within pairs beyond what framework and position explain. Shared question difficulty or recurring wording could contribute. Overlap with Gemma cannot identify the cues either method used.

\begin{table}[!htb]\centering\small
\caption{\textbf{Joint success of Gemma and Words.} Each entry counts pairs. Both means that each method locates both interventions.}
\begin{tabular*}{\linewidth}{@{\extracolsep{\fill}}llrrrr@{}}
\toprule Sample & Gemma setting & Both & Gemma only & Words only & Neither\\\midrule
All 339 & Direct & 146 & 46 & 63 & 84\\
& Thinking & 164 & 60 & 45 & 70\\
Without MathChat (233) & Direct & 59 & 42 & 48 & 84\\
& Thinking & 71 & 56 & 36 & 70\\\bottomrule
\end{tabular*}
\end{table}

\sub{Weighting questions} Questions contribute one to nine pairs. With equal weight per question, the gain for thinking-enabled over direct Gemma is 7.5 points (1.8 to 13.4). Its difference from Words is $-0.7$ points ($-9.2$ to $7.8$). For direct Gemma relative to DeepSeek the equal-question difference is 5.2 points ($-1.9$ to $12.2$). With pair weighting but excluding MathChat, the latter contrast is 3.4 points ($-4.0$ to $10.3$).

\end{document}